# TRIAD: A Tri-Layer Embodied Knowledge Graph for Precondition-Grounded Long-Horizon Planning

Gang Li[1,2,3,4], *Senior Member, IEEE*, Changhao Gong[1,2,3], and Shuo Jiang[1,2,3,4], *Member, IEEE*

[1]Shanghai Research Institute for Intelligent Autonomous Systems, Shanghai 200120, China
[2]National Key Laboratory of Autonomous Intelligent Unmanned Systems, Shanghai 200120, China
[3]College of Electronics and Information Engineering, Tongji University, Shanghai 201804, China
[4]Shanghai Institute of Intelligent Science and Technology, Tongji University, Shanghai 201804, China

*Corresponding author: Changhao Gong (2511984@tongji.edu.cn)*

***Abstract*—Large language model planners often generate physically infeasible long-horizon plans in indoor environments due to weak spatiotemporal state tracking and unverified action preconditions. We present Tri-Layer Representation for Integrated Action and Decision, a neuro-symbolic framework anchored on a persistent tri-layer embodied knowledge graph that decouples dynamic object topology, open-vocabulary affordances, and deterministic precondition–effect schemas. The proposed framework integrates dual-pathway topological search for disambiguated grounding, recursive precondition backtracking for occluded objects and implicit tool dependencies, and execute–monitor–update closed-loop repair for runtime recovery. Evaluated across 556 episodes of the Tri-Layer Semantic Benchmark in a physics-based indoor simulation environment with three large language model backbones, the framework achieves 77.3% oracle and 60.0% non-oracle navigation success with a success weighted by path length of 0.595. For manipulation, it attains 99.0% success on implicit tasks with 0.00% precondition violations, 89.2% goal recall on long-horizon tasks with 1.39% violations, and 98.0% success under 30% rule deletion versus 50.5% for an open-loop large language model paired with Planning Domain Definition Language. A proof-of-concept wheeled-arm robot deployment further confirms platform-agnostic real-world transferability.**

## I. INTRODUCTION

THE autonomy of robots in unstructured indoor environments remains a core challenge in Embodied AI. While learning-based policies [1] — including Vision-Language-Action (VLA) models [2] and Large Language Models [3] (LLMs)—excel at atomic skills, long-horizon tasks require persistent state tracking and structured reasoning beyond end-to-end architectures [4], demanding physically valid skill sequencing [5] that bridges neural generalization with symbolic inference.

**Limitations of Current Paradigms:** Existing approaches fall into two categories with distinct limitations (Fig. 1). First, LLM-centric planners [6], [7] lack real-time physical state grounding and suffer from execution hallucinations, producing plausible yet infeasible plans. Second, Retrieval-Augmented Memory systems [8], [9] index historical observations into flat vector databases. While effective for explicit lookups (e.g., "Where is the apple?"), vector similarity conflates containment, support, and state transitions into an unstructured embedding space [10], [11], causing Logical Amnesia: the agent recalls isolated object snapshots but cannot backtrack from goals to physical preconditions (e.g., inferring “Open” when a tool lies inside a closed container). To overcome both limitations, we propose TRIAD (Tri-Layer Representation for Integrated Action and Decision), anchored on a Tri-Layer Embodied Knowledge Graph (Tri-EKG). The structured graph enforces physical and precondition–effect constraints to verify LLM proposals (eliminating hallucinations), while the LLM dynamically expands the ontology (overcoming symbolic rigidity). This paper makes three contributions:

(1) Tri-Layer Neuro-Symbolic World Model: We formulate a hierarchical embodied knowledge graph unifying dynamic visual grounding (L1), functional affordance ontology (L2), and precondition–effect logic (L3).

(2) Recursive Precondition Backtracking: We introduce a goal-regression mechanism that backward-chains from goal states to resolve occluded objects and implicit tool dependencies intractable for vector-based baselines.

(3) Controlled Benchmark and Real-World Transfer: We construct TLS-Bench across 32 AI2-THOR scenes covering navigation, explicit/implicit manipulation, and 6–8-step long-horizon tasks under strict information parity, and validate zero-shot transfer of the unchanged planning core on a physical wheeled-arm robot with VLM-verified closed-loop replanning.

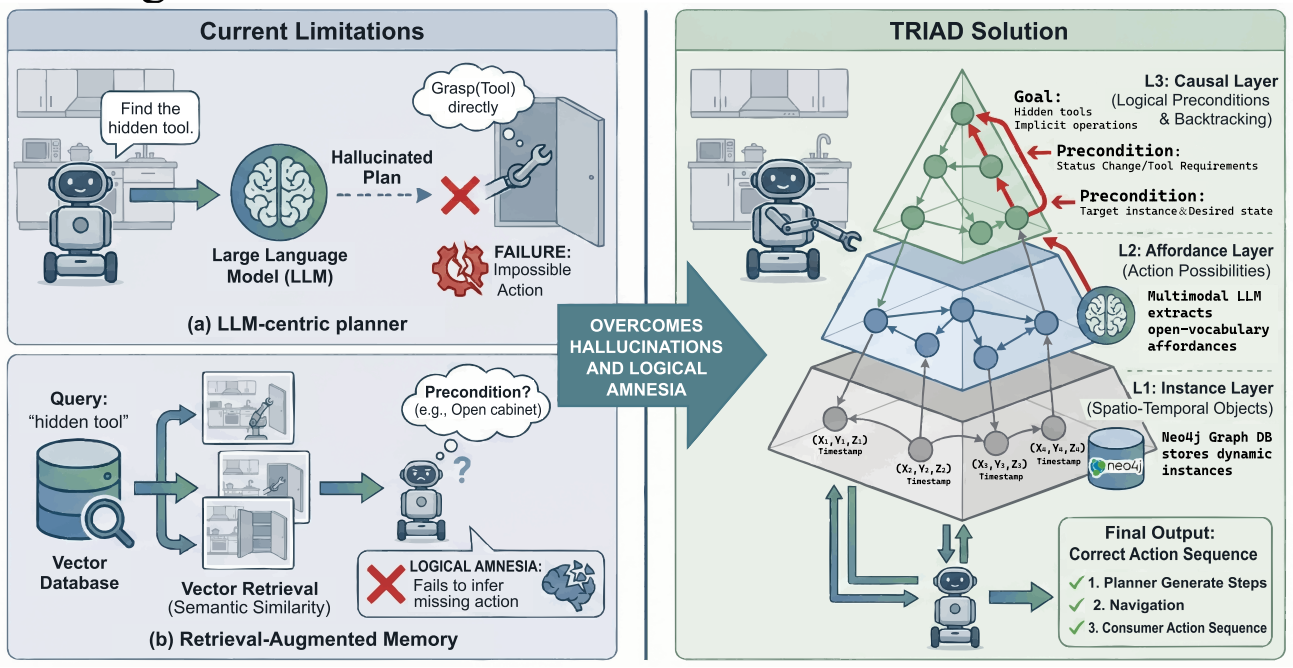

**Fig. 1. Critical Bottleneck.** LLMs hallucinate infeasible actions and flat vector retrieval suffers from logical amnesia, whereas TRIAD resolves implicit preconditions via recursive backtracking over Tri-EKG.

This work was supported by the National Key R&D Program of China (Grant No. 2024YFB4707600), the National Natural Science Foundation of China (Grant Nos. 62422314 and 62273262), the Science and Technology Commission of Shanghai Municipality (Grant No. 24ZR1492700), the China University Industry, University and Research Innovation Fund (Grant No. 2021ZYA03004), the Eastern Talent Program, the Shanghai Pilot Program for Basic Research, and the Fundamental Research Funds for the Central Universities.

## II. RELATED WORK

### *A. Scene-Driven Knowledge Graphs and Structured Representations*

Structured environmental priors are essential for open-world robotic reasoning[12]. Moving beyond geometric mapping, HOGN-TVGN[13] leveraged time-varying Knowledge Graphs (KGs) to capture dynamic object co-occurrences, while TechS[14] and LogiQ[15] integrated temporal logic rules into graph learning for link prediction. Hierarchical 3D scene graphs such as TB-HSU[16], ConceptGraphs[17] and Scene-Driven MMKG[18] explicitly organize indoor spaces (Room–Region–Object) and functional affordances, and Knowledge-based EQA[19] couples 3D scene graphs with ConceptNet via neural program synthesis. However, as noted in [20], these methods primarily act as spatial repositories or extrapolative predictors rather than deductive planners capable of reverse-engineering manipulation prerequisites. TRIAD extends this lineage with a dedicated Action Precondition–Effect Layer ($G_{L3}$), transforming the KG from a passive memory into a neuro-symbolic backward-chaining engine.

### *B. Embodied Navigation with Long-Horizon Memory*

Large-scale Embodied Object Navigation requires memory beyond transient frames. Early open-vocabulary spatial maps anchored dense visual descriptors into 3D geometry: VLMaps[9] fused features into top-down occupancy grids for zero-shot language queries, and ConceptFusion[8] improved granularity by combining global CLIP embeddings with SAM region proposals on 3D point clouds to distinguish fine-grained attributes (e.g., "comfortable chair" vs. "wooden chair"). In parallel, ETPNav[21] builds online topological waypoint graphs achieving strong R2R-CE and RxR-CE performance, yet encodes only spatial reachability and remains agnostic to functional affordances or action precondition constraints.

To capture temporal history, ReMEmbR[20] indexes sequential keyframes and VLM captions into a vector database and uses RAG to answer spatiotemporal navigation queries. VL-KnG[22] structures video streams into a Spatio-Temporal KG for cross-frame object persistence, while JARVIS-1[23] adopts multimodal key-value memory for open-world Minecraft tasks, yet neither encodes explicit action preconditions. Consequently, flat vector retrieval suffers from "Logical Amnesia"[11]: semantic similarity cannot traverse transitive precondition–effect chains (e.g., "apple in fridge" → "fridge closed" → "open fridge"). Whereas ReMEmbR retrieves only the last observed frame of the apple, TRIAD upgrades the memory substrate from flat vectors to a hierarchical tri-layer graph, unlocking Recursive Precondition Backtracking so agents navigate not only to visible targets but also to their implicit physical prerequisites.

### *C. Robot Task Planning and Action Generation*

LLM-based planners such as L3M+P [7] and SMART-LLM [6] decompose abstract goals into executable sequences via few-shot Chain-of-Thought (CoT) prompting. Concurrently, end-to-end Vision-Language-Action models—including TinyVLA [24] and MoManipVLA [25] —excel at visual atomic skill execution, while NavCoT [26], EvolveNav [27], and CKR+ [28] enhance step-level reasoning via trainable CoT stages or external knowledge prompting. DreamArrangement[29] combines diffusion-based target layout generation with vision-language planning for long-horizon object rearrangement. LeSkill[30] addresses long-horizon manipulation through hierarchical reinforcement learning and task-specific skill selection.

However, ungrounded text inference remains vulnerable to physical hallucinations (e.g., boiling water without a stove) and fails to track dynamic container states over long horizons. Recent structured planners mitigate this via 3D scene graphs (3DSGs) or symbolic solvers: Taskography [31] benchmarks PDDL planning over large 3DSGs, SayPlan[32] combines hierarchical 3DSG search with iterative simulator replanning, and AutoGPT+P [33] pairs LLM-mapped affordances with classical PDDL. As contrasted in Table I, unlike SayPlan's forward search or AutoGPT+P's reliance on complete PDDL domain compilation, TRIAD unifies dynamic instance tracking ($G_{L1}$), open-vocabulary affordance inheritance ($G_{L2}$), cycle-safe recursive precondition backtracking ($G_{L3}$), and closed-loop EMU local-patch repair under incomplete rules.

TABLE I
QUALITATIVE COMPARISON OF CLOSELY RELATED PLANNERS

| Method | Dynamic 3D State | Open-Vocab Affordance | Precondition Backtrack | Cycle / Unsat Fallback | Online Repair |
| --- | --- | --- | --- | --- | --- |
| Taskography | Static 3DSG | No | Classical PDDL | Solver-level | No |
| SayPlan | Hierarchical 3DSG | Implicit LLM | Forward LLM | Re-prompt | Iterative check |
| AutoGPT+P | Dynamic scene | LLM-mapped | Classical PDDL | Re-plan | Re-plan |
| ReMEmbR | Vector DB | Implicit VLM | No | No | No |
| SMART-LLM | Text list | Implicit LLM | Forward CoT | No | No |
| **TRIAD (Ours)** | **Dynamic $G_{L1}$** | **Inherited $G_{L2}$** | **Recursive $G_{L3}$** | **Explicit Guard + Fallback** | **EMU Local Patch** |

## III. PROBLEM FORMULATION

We formulate embodied planning as an Augmented Partially Observable Markov Decision Process (Augmented POMDP, Fig. 2), where the Tri-Layer Embodied Knowledge Graph (Tri-EKG) serves as both an external memory and a reasoning engine.

The environment is modeled as a tuple $\mathcal{E} = \langle S, O, A, T \rangle$, where State Space $\boldsymbol{S}$ encodes the agent's pose and physical attributes (location, open/closed, and affordance states) of all objects $O_{bj} = \{o_1, o_2, \cdots, o_N\}$. The global state $S_t \in S$ is only partially observable to the agent. Observation Space $\boldsymbol{O}$ denotes that at each time step t, the agent receives a visual observation vt (RGB-D image) centered on itself and proprioceptive information $p_t$. The history of observations is denoted as $H_t = \{(v_0, p_0), \cdots, (v_t, p_t)\}$. Action Space $\boldsymbol{A}$ consists of two subsets: $A = A_{nav} \cup A_{manip}$. Here, $A_{nav}$ comprises discrete navigation primitives (e.g., MoveAhead, RotateLeft, LookUp), while $A_{manip}$ consists of atomic interaction primitives (e.g., PickUp(o), Open(o), Slice(o)), which typically require satisfying specific preconditions. Transition Function $\boldsymbol{T}$: $s_{t+1} = T(s_t, a_t)$ describes the evolution of the environmental state following the execution of action $a_t$.

**Task 1: Memory-Driven Embodied Navigation.** Given a natural language navigation instruction $I_{nav}$ (e.g., "Find the keys I saw yesterday"), the agent's objective is to generate a navigation action Anav sequence $\pi_{nav} = \{a_1, \ldots, a_k\}$ based on historical observations $H_t$ and the current graph $G$, such that the agent arrives at a target position ptarget where the target object $O_{target}$ is Visible and Reachable. Unlike traditional visual navigation, the core challenge lies in the fact that the target object may be Hidden or Occluded in the current view. The agent must query the structured "memory" **G** to perform a series of cognitive tasks—intent recognition, disambiguation, and target location inference—to complete navigation.

**Task 2: Precondition-Grounded Task Planning and Decomposition.** Given a high-level instruction $I_{task}$ (e.g., "Prepare a sliced apple"), an LLM first decomposes $I_{task}$ into a sequence of subgoals $S_{sub} = \{g_1, g_2, \ldots, g_m\}$. The goal of the planner $\Pi$ is to generate a joint action plan $\pi_{total}$ that must satisfy two conditions: **(a) Semantic Correctness.** The final state $S_{final}$ must satisfy the semantic requirements of $I_{task}$. **(b) Precondition Validity.** For every action $a_i$ in the plan, its dependent precondition $\Phi_{pre}(a_i)$ must be satisfied by either the preceding actions $\{a_1, \ldots, a_{i-1}\}$ in the sequence or the initial environmental state $s_0$ [34].

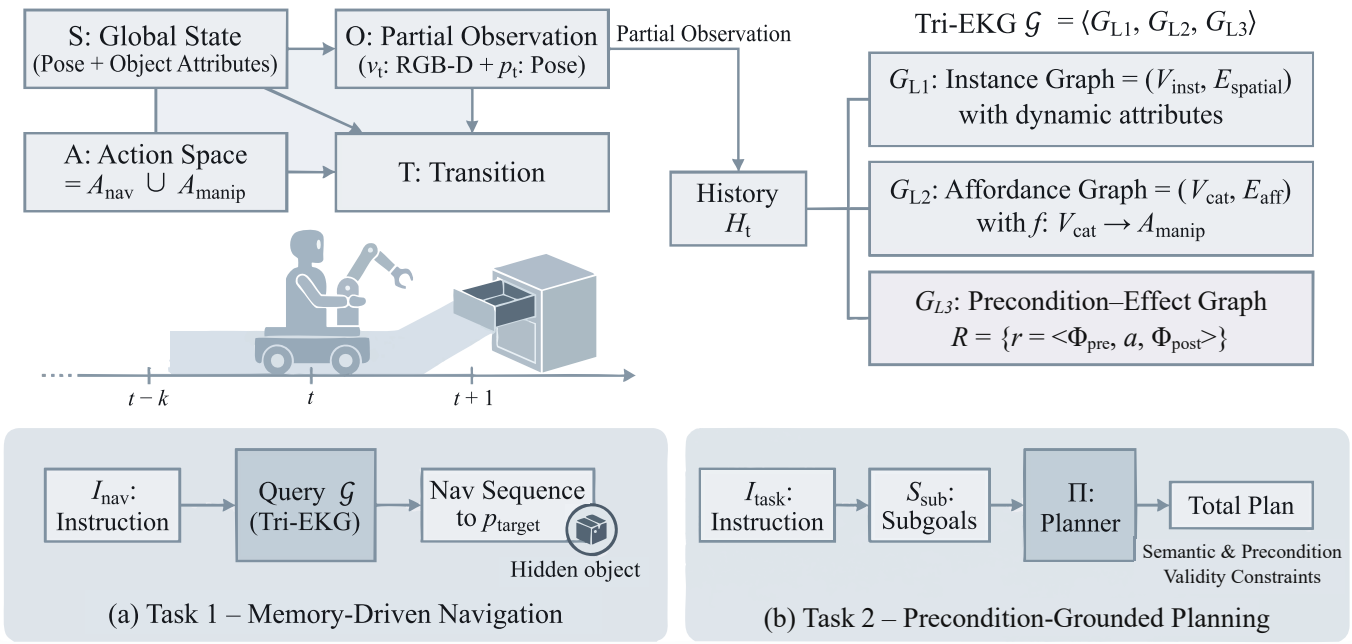

**Fig. 2. Formal problem definition:** Augmented POMDP with hierarchical Tri-Layer Embodied Knowledge Graph supporting two core long-horizon tasks.

# IV. METHODOLOGY

## *A. Bio-inspired Tri-Layered Neuro-Symbolic World Model*

Drawing inspiration from the Complementary Learning Systems (CLS) theory [35], we propose a Tri-Layered Embodied Knowledge Graph as Fig. 3, formalized as a heterogeneous graph $\mathbf{G} = <G_{L1}, G_{L2}, G_{L3}>$ that decouples rapid spatio-temporal episode encoding from stable semantic concepts and precondition–effect logic.

**1) Biomimetic Hierarchical Representation.** Episodic Instance Layer $\mathbf{G_{L1}}$—Analogous to hippocampal short-term working memory, $G_{L1} = (V_{inst}, \mathcal{E}_{spatial})$ models each concrete object instance $v_i \in V_{inst}$ as (1):

$$v_i = \left\langle u_{id}, \mathbf{p}_{3d}, \mathbf{b}_{\text{dim}}, \mathbf{s}_{\text{dyn}}, \mathbf{e}_{\text{vis}}, t_{\text{last}} \right\rangle \tag{1}$$

Here, $\boldsymbol{u}_{\mathbf{id}}$ uniquely indexes identical objects by category and spatial location; $\mathbf{P_{3d}} \in \mathbb{R}^3$ and $\mathbf{b_{dim}} \in \mathbb{R}^3$ store depth-projected 3D centroids and bounding-box extents; $\mathbf{S_{dyn}} = [s_{toggle}, s_{open}, s_{dirty}, \ldots]^T$ tracks real-time discrete affordance states; $\mathbf{e_{vis}} \in \mathbb{R}^d$ stores VLM visual embeddings for open-vocabulary matching; and $\mathbf{t_{last}}$ records recency. Edges $e \in \mathcal{E}_{spatial}$ encode live topological relations (Inside, OnTop, Near) continuously updated from $H_t$ to preserve object permanence.

Affordance Ontology Layer $\mathbf{G_{L2}}$—Analogous to temporal-lobe long-term semantic memory, $G_{L2} = (V_{cat}, E_{aff})$ supports open-vocabulary grounding over abstract categories $c_k \in V_{cat}$ (e.g., Fruit). Each concept stores a semantic alias set $S_k$ = {“Laptop”, “MacBook”, …} and description ddesc to resolve vocabulary mismatch:

$$c_k = \left\langle \text{Label}_k, \mathcal{S}_k, \mathbf{d}_{\text{desc}} \right\rangle \tag{2}$$

where $\mathbf{d_{desc}}$ aids semantic matching when exact labels fail. Edges encode invariant functional affordances via $F_{aff}: V_{cat} \rightarrow A_{manip}$(power set of executable primitives), where $(c_k, a_j) \in \mathcal{E}_{aff}$ holds if and only if action $a_j$ is valid for category $c_k$ as (3):

$$\forall i \in \mathcal{V}_{\text{inst}}, \quad \left( i \overset{\text{InstanceOf}}{\rightarrow} c_k \right) \Rightarrow \text{ValidActions}(i) = \mathcal{F}_{aff}(c_k) \tag{3}$$

Category inheritance lets the agent generalize skills (e.g., Slice) zero-shot to novel instances (e.g., a newly seen Pear).

Action Precondition–Effect Layer $\mathbf{G_{L3}}$—Analogous to the prefrontal cortex, this layer acts as the Symbolic Precondition Reasoning Engine. It governs long-horizon planning by encoding the "physics" of the environment. We formalize $G_{L3} = R = \{r_1, r_2, \ldots, r_n\}$, where $R$ contains two distinct classes of precondition–effect dependencies derived from the project's task definitions.

$$Execute\left(a_{\text{target}}, v_{obj}\right) \Rightarrow \exists v_{\text{tool}} \in Inventory \text{ s.t.} \left( v_{\text{tool}} \overset{\text{InstanceOf}}{\rightarrow} c_{\text{tool}} \right) \tag{4}$$

$$\Phi_{post} \overset{\text{requires}}{\leftarrow} \Phi_{\text{pre}} \Rightarrow Plan = [\ldots, a_{\text{pre}}, a_{op}] \tag{5}$$

We define tool-use constraints, where a rule $r_A \in R$ is represented as a tuple $<a_{target}, c_{tool}>$. This formalism mandates that executing a specific action $a_{target}$ implies the possession of a valid tool instance, expressed as (4). Complementing these physical constraints are state-transition dynamics, which encode the deterministic logic required for resolving implicit tasks. Each rule $r_B \in R$ is modeled as an implication triplet $<\Phi_{pre}, a_{op}, \Phi_{post}>$, indicating that the execution of action a depends on the precondition state $\Phi_{pre}$, and results in the postcondition state $\Phi_{post}$. This inference process is formally denoted as (5).

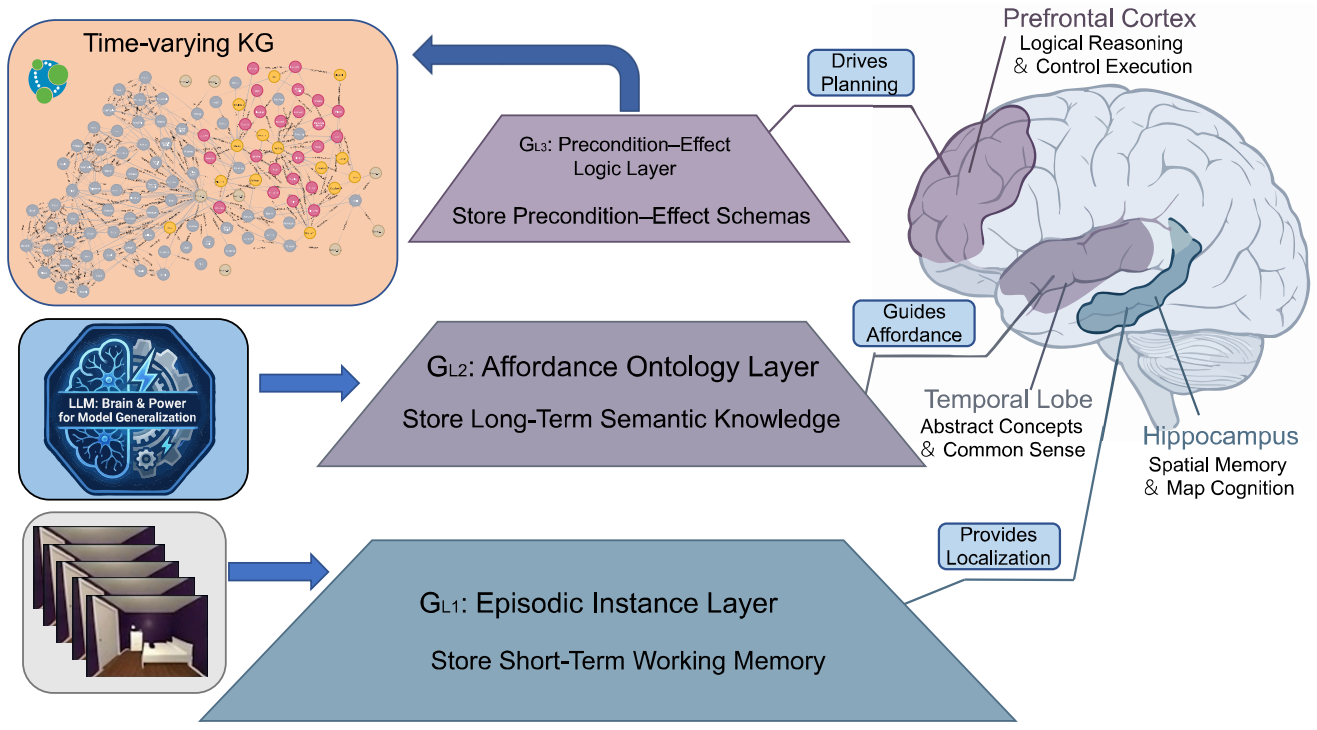

**Fig. 3. Tri-EKG Architecture.** Bio-inspired Tri-EKG architecture mirroring human complementary memory: episodic instance grounding ($G_{L1}$, hippocampus, Bottom), affordance ontology ($G_{L2}$, temporal lobe, Middle), and precondition–effect logic ($G_{L3}$, prefrontal cortex, Top).

**2) Dynamic Memory Consolidation Mechanism.** In biological cognitive systems, memory consolidation is the process by which fragile, specific hippocampal traces are transformed into stable, generalized neocortical knowledge structures. We engineer this "bottom-up" abstraction process via a Sequential Construction Pipeline that evolves the graph from physical grounding to logical reasoning through three algorithmic stages (Fig. 4):

**Stage 1: Episodic Encoding.** A **Hybrid Perception** module extracts 2D bounding boxes and 3D centroids $\mathbf{P}_{\mathbf{3d}}$ from simulator metadata or real-world RGB-D while encoding visual crops into CLIP embeddings $\mathbf{e}_{\mathbf{vis}}$. To maintain object permanence across continuous exploration, a **Spatio-Temporal De-duplication Algorithm** matches new observations $\mathbf{O}_{\mathbf{new}}$ against existing nodes $\mathbf{V}_{\mathbf{exist}}$ via a Dual-Threshold Criterion(6), where $\mathbb{I}(\cdot)$ is the binary indicator, $\mathbf{p}$ and $\mathbf{e}$ denote 3D centroids and CLIP embeddings, and $\tau_{dist}$, $\tau_{sim}$ specify spatial proximity and semantic similarity thresholds, yielding a de-duplicated instance graph $G_{L1}$.

$$Match\left(o_{\text{new}}, v_{\text{exist}}\right) = \mathbb{I}\left(\| \mathbf{p}_{\text{new}} - \mathbf{p}_{\text{exist}} \|_2 < \tau_{\text{dist}}\right) \cdot \mathbb{I}\left(\cos\left(\mathbf{e}_{\text{new}}, \mathbf{e}_{\text{exist}}\right) > \tau_{\text{sim}}\right) \tag{6}$$

**Stage 2: Semantic Abstraction.** Once instances stabilize in $G_{L1}$, **Type Aggregation** identifies novel categories. For each emerging type $\boldsymbol{T}$, **LLM-Driven Ontology Expansion** retrieves semantic aliases and functional affordances, instantiating concept nodes in $G_{L2}$ linked to $G_{L1}$ instances via ***INSTANCE_OF*** edges. This **Knowledge Injection** establishes a hierarchical inheritance structure, enabling the agent to infer that a specific “Apple 1” inherits the general affordance “Edible” from the abstract concept “Apple”, thereby facilitating zero-shot generalization.

**Stage 3: Precondition Schema Acquisition.** Using the LLM as a symbolic rule inducer, **Task-Driven Induction** decomposes representative long-horizon tasks into transition triplets *<InitialState, Action, Goal>* stored in $G_{L3}$. Through **Hierarchical Linking**, rules anchor to abstract L2 concepts (e.g., LightSwitch) rather than individual L1 instances, ensuring scalable inheritance without instance-level rule enumeration.

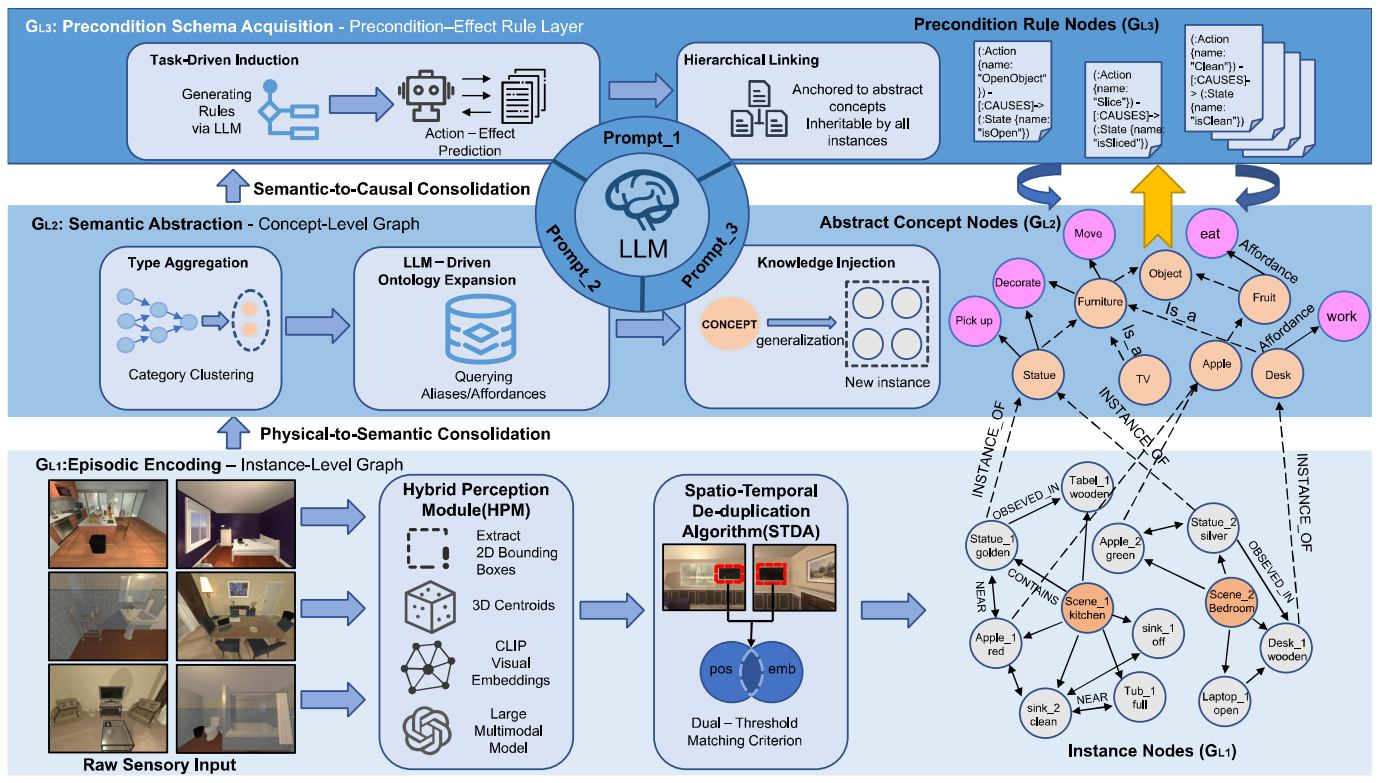

**Fig. 4. Dynamic Memory Consolidation Mechanism Flowchart.**

## *B. Neuro-Symbolic Synergistic Reasoning and Planning*

Building on Tri-EKG, we formulate policy $\mathbf{\Pi}$ as a Graph-Theoretic Retrieval and Reasoning process coupling LLM semantic versatility with structural determinism, ensuring every generated action lies in valid space $\boldsymbol{A}$ and satisfies physical constraints in $\boldsymbol{S}$.

**1) Topological Intent Resolution via Dual-Pathway Search.** To map navigation instruction $I_{nav}$ to target pose $\mathcal{E}_{target}$, we employ **Dual-Pathway Search** over $\mathbf{G}$. For unique targets without spatial modifiers, Deterministic Instance Localization extracts intent $o^*$ and directly traverses topological relation Robs (***OBSERVED_IN***) as $\mathcal{E}_{target} \approx \text{Location}(\mathbf{R}_{\mathbf{obs}}(o^*))$, avoiding coordinate hallucination. When $I_{nav}$ implies spatial constraints, Hierarchical Topological Filtering extracts constraint $\mathbf{C}_{\mathbf{space}}$ via the LLM to define candidate scenes $\mathbf{S}_{\mathbf{cand}}$ and prunes $\mathbf{O}_{\mathbf{bj}}$ to a valid subset(7), after which semantic matching over $G_{L2}$ attributes disambiguates identical instances in $\mathbf{O}_{\mathbf{valid}}$ to select otarget.

$$\mathcal{O}_{\text{valid}} = \left\{ o \in \mathcal{O}_{bj} \mid \mathcal{R}_{\text{obs}}(o) \in \mathcal{S}_{\text{cand}} \right\} \tag{7}$$

Upon successfully identifying the unique target instance $o_{target}$, the planner retrieves its 3D centroid $p_{target}$ from $G_{L1}$, computes an adjacent interaction pose, and invokes a Metric-Topological Path Generator to synthesize a collision-free sequence $\pi_{nav} = \{a_1, \ldots, a_k\}$, avoiding end-to-end coordinate hallucinations.

**2) Affordance-Aware and Precondition-Driven Task Planning.** To map $I_{task}$ into executable plan $\pi_{total}$ (Fig. 5), a **Schema-Aware Decomposition Protocol** uses the LLM as a semantic parser and Tri-EKG as the logic engine. For tool-use tasks, Affordance Grounding decomposes $I_{task}$ into functional predicate $\Phi_{func}$ and queries $G_{L2}$ for valid tool categories and primitive $\mathbf{a} \in \boldsymbol{A}_{\boldsymbol{manip}}$. For implicit state-change tasks, $G_{L3}$-Based Inverse Precondition Chaining queries transition dynamics $\boldsymbol{T}$ to deduce required action $\mathbf{a}_{\mathbf{req}} \in \boldsymbol{A}_{\boldsymbol{manip}}$ whose effect satisfies $I_{task}$, anchoring all steps to atomic primitives in $\boldsymbol{A}_{\boldsymbol{manip}}$ for zero-shot Sim-to-Real transfer.

**3) Recursive Neuro-Symbolic Backtracking.** To enforce Precondition Validity over occluded objects and nested dependencies, we introduce a Recursive Goal-Regression Algorithm. Given the current state $\mathbf{s}_{\mathbf{curr}}$ from $\mathbf{G}$ and planned action $\mathbf{a_{target}} \in \pi_{total}$ with precondition $\Phi_{pre}(a_{target})$, the discrepancy is computed as (8).

$$\Delta = \Phi_{\text{pre}} \left( a_{\text{target}} \right) / \mathbf{s}_{\text{curr}} \tag{8}$$

If $\Delta$ is non-empty, the system recursively queries the Precondition–Effect Layer to identify antecedent actions $\mathbf{a_{pre}} \in \boldsymbol{A_{manip}}$ whose effects satisfy the missing conditions (e.g., generating Open(Drawer) to satisfy Visible(Object)). Regression repeats until all prerequisites resolve, yielding a topologically ordered, closed-loop verifiable plan $\pi_{total}$. This recursive mechanism transforms disconnected semantic inferences into a logically consistent chain of primitives. By integrating L2/L3 knowledge into the loop, the system achieves closed-loop robustness, capable of self-correcting and handling implicit physical constraints that pure learning-based methods typically fail to address.

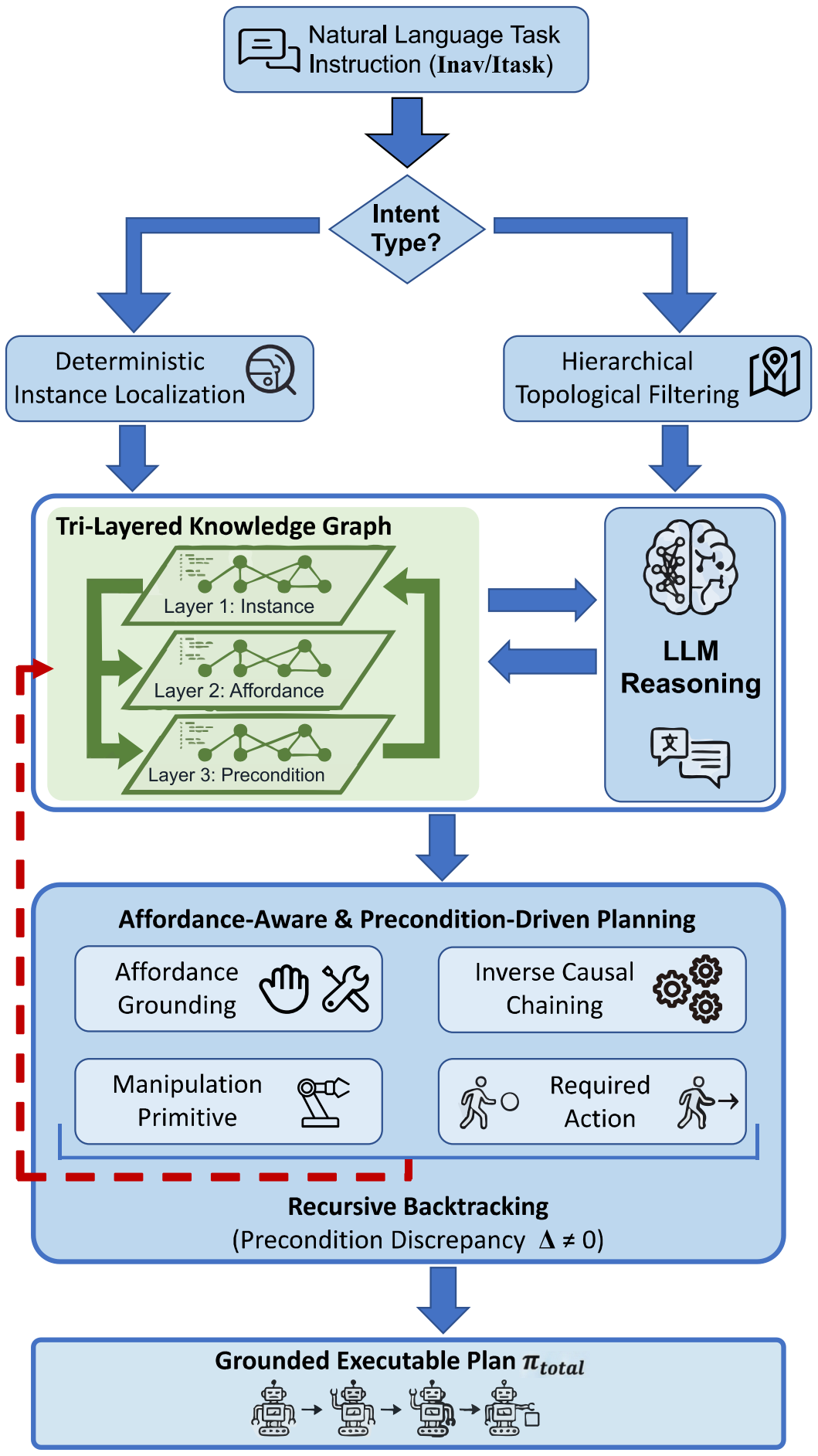

**Fig. 5. Neuro-Symbolic Synergistic Reasoning and Planning Framework Flowchart.**

### *C. State-Aware Closed-Loop Execution*

Unlike open-loop planners, TRIAD implements a continuous Execute–Monitor–Update (EMU) closed loop that treats execution as active state estimation, combining runtime feedback with platform-agnostic actuation.

**1) Feedback-Driven Repair and Interactive Memory Consolidation.** Because robotic execution faces partial observability and disturbances, we formalize runtime control as State Transition Verification. For each planned step $\mathbf{a_t}$ in $\boldsymbol{\pi^*} = \mathbf{[a_1, \ldots, a_n]}$, the agent receives feedback $\mathbf{<s_{t+1}, \boldsymbol{\delta}_{success}, \boldsymbol{\varepsilon}_{msg}>}$. Any execution failure triggers Adaptive Re-planning, injecting $\varepsilon_{msg}$ (e.g., “Object obstructed”) back into the Precondition Reasoner to synthesize a local patch $\pi_{patch}$ without full-plan regeneration. Beyond error recovery, the closed loop supports Interactive Semantic Densification via Human-in-the-Loop Consolidation: positive verification registers the user's query phrase as a permanent alias on the target $G_{L1}$ node (Alias Injection), whereas negative refinement (e.g., "No, the red one") invokes $G_{L2}$ Semantic Relocalization. During idle scanning, Incremental Graph Fusion continuously updates dynamic states (e.g., Closed → Open) and merges novel instances via **Section IV-A**'s spatio-temporal de-duplication.

**2) Platform-Agnostic Sim-to-Real Architecture.** To decouple cognition from hardware kinematics, a **Hierarchical Action Decoupling Protocol** separates reasoning—operating over hardware-independent semantic actions $A_{sem}$ (e.g., Heat, Clean) from $G_{L2}$—from physical actuation via a learnable Semantic Binding Function $\boldsymbol{\beta}$ as(9).

$$\mathcal{A}_{\text{sem}} \times \mathcal{E}_{\text{context}} \rightarrow \mathcal{A}_{\text{robot}} \tag{9}$$

Here, $A_{robot}$ corresponds to $A_{manip}$ for the target embodiment (e.g., *ToggleOn* in simulation vs. *JointImpedance_Control* on physical manipulators). Migrating to a new platform requires updating only the primitive registry and $\boldsymbol{\beta}$, keeping $G_{L1}$–$G_{L3}$ invariant for zero-shot Sim-to-Real transfer.

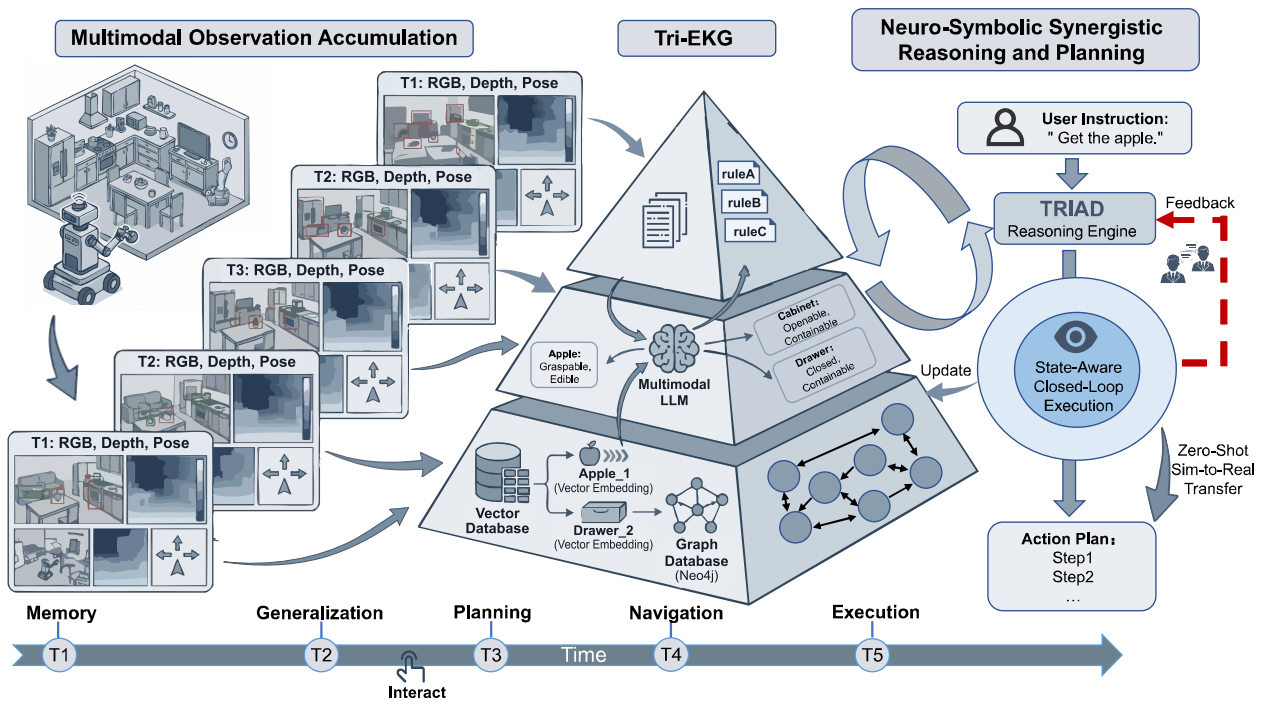

**Fig. 6. TRIAD Overall Architecture.** Overall TRIAD architecture integrating multimodal observation accumulation, Tri-EKG memory consolidation, recursive precondition backtracking, and closed-loop EMU execution.

## V. DATASET

Existing embodied benchmarks rarely evaluate episodic grounding, open-vocabulary affordance generalization, and multi-step precondition reasoning jointly: RoboTHOR [36] and HOGN-TVGN [13] focus on explicit navigation goals without manipulation preconditions, while ManipulaTHOR [37] and SMART-LLM [6] do not jointly stress-test persistent topological memory against occluded tools and nested precondition chains. We therefore introduce the Tri-Layer Semantic Benchmark (TLS-Bench) in AI2-THOR 5.0 [38] to evaluate the synergy of $G_{L1}$, $G_{L2}$, and $G_{L3}$.

TLS-Bench is constructed via a three-stage semi-automated pipeline across 32 AI2-THOR scenes spanning four room categories (Kitchen, Bedroom, Living Room, Bathroom; 8 layouts each), partitioned into 20 Seen development and 12 held-out Unseen test scenes. First, State-Constrained Template Generation extracts verified object poses, affordance states, and receptacle containment relations. Second, LLM-Augmented Paraphrasing converts structured seeds into natural, indirect instructions (e.g., "Find Apple" → "I am hungry, find me a fruit"). Third, Simulation-Based Validation confirms physical reachability, tool availability, and reproducible occlusion states in AI2-THOR.

TLS-Bench is structured into two primary tiers, corresponding directly to the cognitive depth required by the Tri-EKG architecture:

**Tier I: Memory-Driven Navigation (Task 1).** Targeting $G_{L1}$ and $G_{L2}$, Tier I spans five balanced categories (30 episodes each): Basic Instance (unique entities), Spatial Constraint (cross-room disambiguation), Visual Feature (attribute matching), Affordance Nav (indirect functional queries via $G_{L2}$), and Temporal Retrieval (two-target sequential history).

**Tier II: Precondition-Grounded Task Planning (Task 2).** Targeting $G_{L2}$ and $G_{L3}$, Tier II spans three difficulty levels: Level 1 - Explicit (150 episodes; direct Open, ToggleOn, Pickup, FillWithLiquid, and PutObject commands); Level 2 - Implicit (200 episodes across Type A hidden tool-use constraints, Type B implicit state resolution, and Type C composite container-plus-state transitions); and Level 3 - Long-Horizon (56 episodes, 6–8 key actions, depth 2–3 nested preconditions across Retrieve-and-Heat, Clean-and-Store, Slice-and-Chill, and Slice-and-Heat workflows). The statistical composition and action-horizon characteristics of TLS-Bench are summarized in Table II (with representative simulation examples shown in Fig. 7).

TABLE II
STATISTICAL COMPOSITION OF TLS-BENCH

| Tier | Task Category | Reasoning Type | Example Query | Key Actions (Min/Avg/Max) | Count |
|---|---|---|---|---|---|
| **Tier I (150)** | **Navigation** | Basic Instance | "Where is the AlarmClock?" | 1 / 1.00 / 1 | 30 |
| | | Spatial Constraint | "Find the book in the bedroom." | 1 / 1.00 / 1 | 30 |
| | | Visual Feature | "Find the red vase." | 1 / 1.00 / 1 | 30 |
| | | Affordance Nav | "Find something to wash hands." | 1 / 1.00 / 1 | 30 |
| | | Temporal Retrieval | "Where was the mug initially?" | 2 / 2.00 / 2 | 30 |
| **Tier II (406)** | **Planning** | **Level 1-Explicit** | "Pick up the apple." | 1 / 1.40 / 3 | 150 |
| | | **Level 2-Type A (Tool)** | "Clean the dirty table." | 3 / 3.00 / 3 | 70 |
| | | **Level 2-Type B (State)** | "It is too dark here." | 1 / 1.16 / 2 | 70 |
| | | **Level 2-Type C (Composite)** | "Cook a sliced apple." | 2 / 2.00 / 2 | 60 |
| | | **Level 3-Long-Horizon** | "Slice apple, heat in microwave" | 6 / 6.75 / 8 | 56 |
| **Total** | 20 Seen Dev + 12 Unseen Test Scenes | | | **1–8** | **556** |

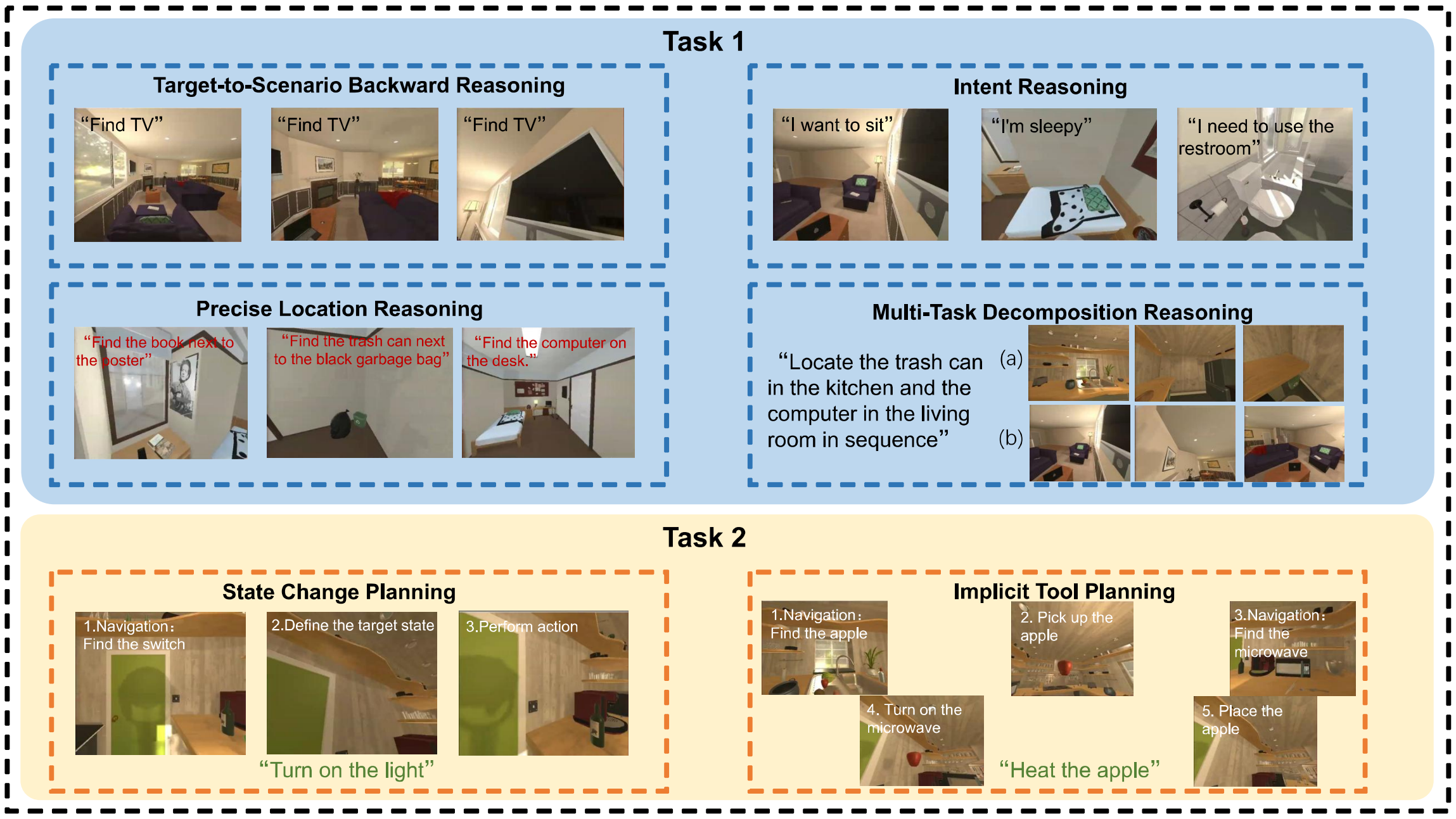

**Fig. 7. Example Diagram of Tasks in Simulation Environment**

## VI. EXPERIMENTAL RESULTS AND ANALYSIS

To comprehensively evaluate the proposed Tri-EKG architecture and neuro-symbolic planning framework, we conduct large-scale quantitative simulation experiments across all 556 episodes of TLS-Bench, followed by a qualitative real-world deployment study. Our experiments are designed to answer three core questions: (1) Does structured tri-layer memory ($G_{L1}$, $G_{L2}$, $G_{L3}$) outperform strong zero-context, flat-context, retrieval, scene-graph, and open-loop symbolic baselines under identical information access? (2) Does the synergy between Recursive Neuro-Symbolic Backtracking and closed-loop EMU repair improve executability, eliminate precondition violations, and remain robust when $G_{L3}$ rules are incomplete? (3) Do these architectural gains generalize consistently across both frontier flagship and lightweight LLM backbones as well as unseen floor layouts?

### *A. Experimental Setup and Evaluation Metrics*

**Environment, Fair-Comparison Protocol, and Baselines.** We utilize AI2-THOR 5.0 as our high-fidelity physics simulation testbed across all 32 interactive indoor scenes (20 Seen, 12 Unseen). To ensure strict Information Parity and eliminate any ground-truth hint leakage, every compared planner receives only explored scene observations (never ground-truth task solutions or hidden target IDs), and all manipulation methods are evaluated under uniform physical precondition enforcement. Table III specifies the exact environmental inputs provided to every method. To verify cross-family and cross-scale generalization, we evaluate three modern LLM backbones spanning two model families: GPT-6.1-Sol (OpenAI flagship), Claude-Sonnet-5.5 (Anthropic flagship), and Claude-Haiku-5.5 (lightweight fast model). We benchmark TRIAD (Ours) against six representative baselines: (i) **Zero-Context LLM** (prompt-only planner), (ii) **Flat-Context LLM** (receives the exact same explored object states, $G_{L2}$ affordance aliases, and $G_{L3}$ rules serialized as flat JSON to isolate structural graph benefits from information access), (iii) **SMART-LLM** [6] (two-stage CoT decomposition), (iv) **ReMEmbR** [20] (retrieval-augmented episodic navigation baseline), (v) **SayPlan-style** [32] (3D scene-graph planner), and (vi) **LLM+PDDL** [33] (open-loop symbolic solver without closed-loop EMU repair).

**Evaluation Metrics.** Beyond binary task completion, we report five process-oriented metrics that decouple semantic grounding, physical safety, and execution efficiency:

- **Success Rate (SR):** Binary episode completion rate, equal to 1 if all terminal physical goal predicates are satisfied in AI2-THOR and 0 otherwise.
- **Goal Condition Recall (GCR):** Fraction of target physical subgoal predicates achieved per episode, capturing partial progress on multi-step and long-horizon tasks.
- **Success weighted by Path Length (SPL) and Action Steps (SAS):** For non-oracle discrete navigation, SPL measures true Euclidean path efficiency, defined as (10), where $L_{opt}$ is the shortest geodesic path length and $L_{act}$ is the actual traveled path length:

$$SPL = \frac{L_{opt}}{\max\left(L_{opt}, L_{act}\right)} \times SR \tag{10}$$

For manipulation tiers, we decouple efficiency via Success weighted by Action Steps (SAS) as (11), where $N_{opt}$ and $N_{act}$ denote the optimal and executed action counts:

$$SAS = \frac{N_{opt}}{\max\left(N_{opt}, N_{act}\right)} \times SR \tag{11}$$

- **Executability (Exec):** Ratio of physically executable actions to total issued steps, quantifying grounding fidelity and freedom from action hallucinations.
- **Precondition Violation Rate (PVR):** Normalized rate of physical precondition violations (interacting with occluded/closed containers or invoking tool-dependent primitives without holding a valid tool) per attempted interaction step. A lower PVR directly reflects stronger adherence to $G_{L3}$ precondition–effect constraints.

TABLE III
INFORMATION ACCESS PARITY ACROSS EVALUATED METHODS

| Method | Explored Objects | Dynamic States | Affordance Ontology | Precondition Rules | Execution Feedback |
|---|---|---|---|---|---|
| LLM Baseline (Zero-Context) | No | No | No | No | No |
| Flat-Context LLM | Yes | Yes | Yes | Yes | Yes |
| ReMEmbR | Vector DB | Vector DB | No | No | No |
| SMART-LLM | Yes | Yes | No | No | No |
| SayPlan-style | 3DSG | Yes | No | No | Yes |
| LLM+PDDL | Yes | Yes | Yes | PDDL | Yes |
| **TRIAD (Ours)** | $\mathbf{G_{L1}}$ | $\mathbf{G_{L1}}$ | $\mathbf{G_{L2}}$ | $\mathbf{G_{L3}}$ | **EMU** |

### *B. Simulation Experiments*

**1) Task 1: Memory-Driven Embodied Navigation.** We evaluate memory-driven spatial grounding on TLS-Bench Tier I (150 episodes) under two complementary regimes: (a) an Oracle Navigation protocol across all 150 episodes and all three LLM backbones to isolate pure semantic/topological grounding, and (b) a Non-Oracle Real Discrete Navigation protocol across 60 stratified episodes on GPT-6.1-Sol using discrete MoveAhead and Rotate actions in AI2-THOR to measure true metric path SPL. Results are summarized in Table IV and Table V.

Under strict zero-GT-leakage Information Parity on GPT-6.1-Sol (Table IV), **TRIAD** achieves the highest Oracle Grounding SR of **77.3%** (GCR 80.0%), outperforming Zero-Context LLM (74.0%), Flat-Context LLM (74.7%), SMART-LLM (70.7%), SayPlan-style (70.0%), LLM+PDDL (75.3%), and ReMEmbR (54.7%). Crucially, under Non-Oracle Real Discrete Navigation (n = 60, MoveAhead/Rotate physics), TRIAD maintains the highest Real-Nav SR (**60.0%**, GCR 65.8%, Exec 79.4%) and true Euclidean path **SPL (0.595)**, surpassing Zero-Context LLM (50.0% SR, 0.493 SPL), SMART-LLM (51.7% SR, 0.511 SPL), LLM+PDDL (53.3% SR, 0.528 SPL), SayPlan-style (55.0% SR, 0.545 SPL), and ReMEmbR (43.3% SR, 0.428 SPL), while Claude-Sonnet-5.5 (56.7% SR, 0.560 SPL) and lightweight Claude-Haiku-5.5 (53.3% SR, 0.527 SPL) match or exceed flagship baselines. The 17.3% gap between Oracle (77.3%) and Real-Nav (60.0%) cleanly isolates low-level collision avoidance as an independent bottleneck separate from high-level memory grounding.

Table V dissects grounding accuracy across the five Task 1 query categories. Whereas vector-only retrieval (ReMEmbR) and pure 3D scene-graph prompting (SayPlan-style) struggle severely on indirect functional queries in **Type C** (Functional Affordance Grounding)—scoring only 13.3% and 40.0%, respectively—TRIAD reaches **80.0% SR** (+66.7% over ReMEmbR and +40.0% over SayPlan-style). This margin directly validates the Dual-Pathway Topological Search mechanism over GL1 and GL2, which maps colloquial aliases and functional intent onto verified category affordances before grounding metric target poses.

TABLE IV
PERFORMANCE ON TASK 1

| Method | Backbone | Oracle SR ↑ | Real-Nav SR ↑ | Real-Nav SPL ↑ |
| --- | --- | --- | --- | --- |
| Zero-Context LLM | GPT-6.1-Sol | 74.0% | 50.0% | 0.493 |
| Flat-Context LLM | GPT-6.1-Sol | 74.7% | **60.0%** | **0.595** |
| SMART-LLM | GPT-6.1-Sol | 70.7% | 51.7% | 0.511 |
| ReMEmbR | GPT-6.1-Sol | 54.7% | 43.3% | 0.428 |
| SayPlan-style | GPT-6.1-Sol | 70.0% | 55.0% | 0.545 |
| LLM+PDDL | GPT-6.1-Sol | 75.3% | 53.3% | 0.528 |
| **TRIAD (Ours)** | **GPT-6.1-Sol** | **77.3%** | **60.0%** | **0.595** |
| **TRIAD (Ours)** | **Claude-Sonnet-5.5** | **76.0%** | **56.7%** | **0.560** |
| **TRIAD (Ours)** | **Claude-Haiku-5.5** | **73.3%** | **53.3%** | **0.527** |

TABLE V
CATEGORY-WISE GROUNDING ACCURACY ON TASK 1 (GPT-6.1-SOL, 30 EPISODES)

| Category | Task Description | ReMEmbR (Fair) | SayPlan-style | TRIAD (Ours) | Δ vs. ReMEmbR |
| --- | --- | --- | --- | --- | --- |
| Type A | Basic Instance Retrieval | 33.3% | 80.0% | 76.7% | +43.4% |
| Type B | Spatial Constraint Resolution | 66.7% | 66.7% | **66.7%** | +0.0% |
| Type C | Functional Affordance Grounding | 13.3% | 40.0% | **80.0%** | +66.7% |
| Type D | Visual / Direct Attribute | 90.0% | 90.0% | **90.0%** | +0.0% |
| Type E | Temporal / Multi-Target Retrieval | 70.0% | 73.3% | **73.3%** | +3.3% |
| **Total** | **Overall Performance (150)** | **54.7%** | **70.0%** | **77.3%** | **+22.6%** |

**2) Task 2: Precondition-Grounded Manipulation and Long-Horizon Planning.** Transitioning to manipulation and multi-step planning on TLS-Bench Tier II, we benchmark TRIAD against Zero-Context LLM, Flat-Context LLM, SMART-LLM, SayPlan-style, and open-loop LLM+PDDL across all three modern LLM backbones. Table VI and Fig. 8 present the complete quantitative comparison.

On **Level 1 (Explicit, n = 150)** using GPT-6.1-Sol, TRIAD leads across all metrics (85.3% SR, 94.2% GCR, 94.3% Exec, 0.840 SAS, 0.00% PVR), outperforming all baselines (79.3%–82.7% SR), whereas SMART-LLM's CoT over-decomposition yields the lowest step efficiency (0.649 SAS).

On **Level 2 Implicit (n = 200)**, hidden tools and closed containers expose sharp structural gaps: Zero-Context LLM (61.0% SR, 51.50% PVR) and SMART-LLM (60.5% SR, 34.29% PVR) repeatedly act without retrieving required tools, while Flat-Context LLM (92.5% SR), open-loop LLM+PDDL (93.5% SR, 3.17% PVR), and SayPlan-style (95.5% SR, 2.67% PVR) still suffer grounding or schema misses. In contrast, TRIAD achieves 99.0% SR, 99.3% GCR, 96.5% Exec, 0.908 SAS, and 0.00% PVR. On **Level 3 Long-Horizon (n = 56, 6–8 actions)**, TRIAD attains the highest GCR (89.2%) while cutting PVR to 1.39%—a **16×–17×** safety gain over Zero-Context LLM (24.04%), Flat-Context LLM (22.74%), and SayPlan-style (22.03%), and **9×** lower than LLM+PDDL (12.70%).

Cross-backbone results (Table VI, Fig. 8(b)) confirm that these gains are architectural rather than model-specific: across GPT-6.1-Sol, Claude-Sonnet-5.5, and Claude-Haiku-5.5, TRIAD sustains 97.0%–99.0% SR (0.00% PVR) on Level 2

Implicit and 1.31%–1.54% PVR on Level 3. Notably, equipping lightweight Claude-Haiku-5.5 with TRIAD yields 89.8% combined SR on Level 2 + Level 3, surpassing bare flagship GPT-6.1-Sol and Claude-Sonnet-5.5 (62.1%) by +27.7% and Flat-Context flagships (83.6% / 82.4%) by +6.2%–7.4%.

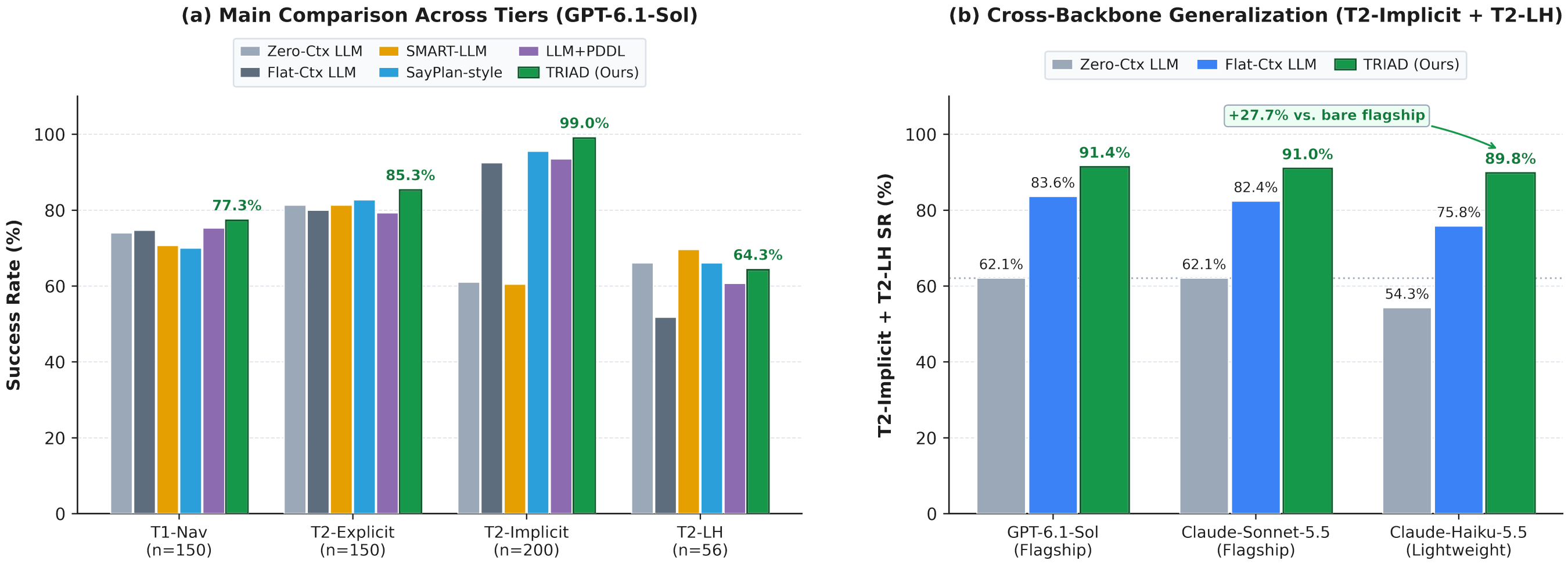

**Fig. 8. Quantitative comparison on TLS-Bench (n = 556).** (a) Success rates of six planners on GPT-6.1-Sol across all four tiers; (b) cross-backbone generalization on T2-Implicit + T2-LH (n = 256), demonstrating that lightweight Claude-Haiku-5.5 equipped with TRIAD (89.8% SR) outperforms bare flagship GPT-6.1-Sol and Claude-Sonnet-5.5 (62.1% SR) by +27.7%.

TABLE VI
PERFORMANCE ON TASK2

| Method | Backbone | Level | SR ↑ | Exec ↑ | PVR ↓ | GCR ↑ | SAS ↑ |
|---|---|---|---|---|---|---|---|
| | | Level 1 (Explicit) | 81.3% | 89.2% | 3.33% | 88.4% | 0.733 |
| Zero-Ctx LLM | GPT-6.1-Sol | Level 2 (Implicit) | 61.0% | 61.8% | 51.50% | 61.7% | 0.576 |
| | | Level 3 (Long-Hor.) | 66.1% | 62.9% | 24.04% | 86.8% | **0.590** |
| | | Level 1 (Explicit) | 80.0% | 91.4% | 0.67% | 88.9% | 0.800 |
| Flat-Ctx LLM | GPT-6.1-Sol | Level 2 (Implicit) | 92.5% | 89.2% | **0.00%** | 92.5% | 0.885 |
| | | Level 3 (Long-Hor.) | 51.8% | 56.4% | 22.74% | 75.9% | 0.478 |
| | | Level 1 (Explicit) | 81.3% | 89.5% | 2.18% | 88.9% | 0.649 |
| SMART-LLM | GPT-6.1-Sol | Level 2 (Implicit) | 60.5% | 70.1% | 34.29% | 61.2% | 0.491 |
| | | Level 3 (Long-Hor.) | **69.6%** | 65.2% | 21.36% | 88.2% | 0.535 |
| | | Level 1 (Explicit) | 82.7% | 91.0% | 0.90% | 89.8% | 0.742 |
| SayPlan-style | GPT-6.1-Sol | Level 2 (Implicit) | 95.5% | 94.9% | 2.67% | 97.0% | 0.850 |
| | | Level 3 (Long-Hor.) | 66.1% | 64.3% | 22.03% | 87.5% | 0.573 |
| | | Level 1 (Explicit) | 79.3% | 90.0% | 1.00% | 88.2% | 0.793 |
| LLM+PDDL | GPT-6.1-Sol | Level 2 (Implicit) | 93.5% | 93.7% | 3.17% | 95.8% | 0.871 |
| | | Level 3 (Long-Hor.) | 60.7% | 59.1% | 12.70% | 85.7% | 0.513 |
| | | Level 1 (Explicit) | **85.3%** | **94.3%** | **0.00%** | **94.2%** | **0.840** |
| **TRIAD (Ours)** | **GPT-6.1-Sol** | Level 2 (Implicit) | **99.0%** | 96.5% | **0.00%** | **99.3%** | **0.908** |
| | | Level 3 (Long-Hor.) | 64.3% | 62.9% | 1.39% | **89.2%** | 0.530 |
| | | Level 1 (Explicit) | **85.3%** | **94.3%** | **0.00%** | **94.2%** | **0.840** |
| **TRIAD (Ours)** | **Claude-Sonnet-5.5** | Level 2 (Implicit) | 98.5% | 96.2% | **0.00%** | 99.0% | 0.906 |
| | | Level 3 (Long-Hor.) | 64.3% | **69.3%** | **1.31%** | 87.2% | 0.570 |
| | | Level 1 (Explicit) | **85.3%** | **94.3%** | **0.00%** | **94.2%** | **0.840** |
| **TRIAD (Ours)** | **Claude-Haiku-5.5** | Level 2 (Implicit) | 97.0% | **96.6%** | **0.00%** | 98.0% | 0.901 |
| | | Level 3 (Long-Hor.) | 64.3% | 68.4% | 1.54% | 86.9% | 0.578 |

## *C. Real-World Deployment and Sim-to-Real Transfer*

To validate physical grounding and zero-shot Sim-to-Real transfer, we deployed TRIAD on a fourth-generation Leju Robotics wheeled-arm robot in an unstructured indoor arena integrating kitchen, living room, healthcare, and bedroom zones (Fig. 9). Adhering to Platform-Agnostic Semantic Decoupling, the cognitive core (Tri-EKG, Graph-Based Planner, and LLM precondition reasoner) remains unchanged while only the ROS sensory-motor interface is rewritten.

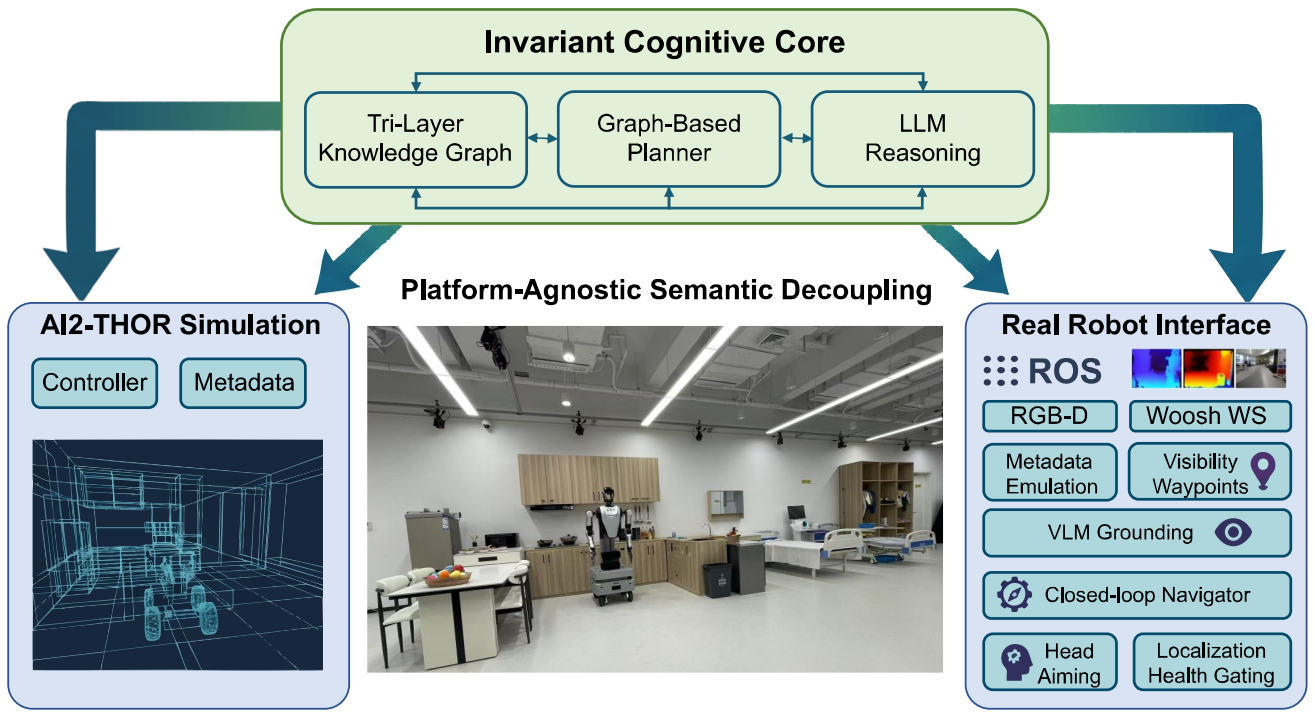

**Fig. 9. Real-Robot Deployment of TRIAD.** The real-world experimental setup was constructed utilizing a wheeled-arm robotic platform, based on a training arena designed for long-horizon complex tasks across four distinct scenes.

Replacing simulator metadata with noisy perception, we adopt Map-First Topological Initialization: a SLAM backend first builds a persistent global frame, after which live RGB-D streams are processed by an open-vocabulary VLM to extract target bounding boxes, project 3D coordinates into the global map, and conservatively fuse verified entities into $G_{L1}$ to suppress false positives.

Crucially, this continuous perception-to-memory pipeline translates unconstrained human intents into precise physical instance grounding. Given an abstract command, $G_{L2}$ and $G_{L3}$ deduce the required semantic concept from affordance and precondition logic, after which Dual-Pathway Topological Search queries $G_{L1}$ for exact mapped coordinates. This ensures that our strong spatial grounding performance—77.3% Oracle grounding SR in simulation—transfers seamlessly to reality, synthesizing accurate *robot_pose_in_map* waypoints with camera pitch-aiming orientations despite dynamic obstacles or odometry drift.

Furthermore, unlike AI2-THOR's abstract state transitions, physical manipulation requires fine-grained motor dexterity. Since our core contribution targets high-level intent resolution and precondition-grounded planning rather than low-level motor control, we introduce a sensory-motor abstraction layer to isolate and evaluate the cognitive planner. After autonomous navigation to the target zone, the robot verbally broadcasts its planned atomic intent; a human operator executes the physical grasp and triggers an RGB/VLM state-update confirmation, returning control to the planner. Whenever state verification fails, TRIAD invokes Recursive Precondition Backtracking over the local subgraph to synthesize corrective steps (e.g., repositioning or selecting an alternative tool with synonymous affordances), maintaining closed-loop coherence in noisy physical environments.

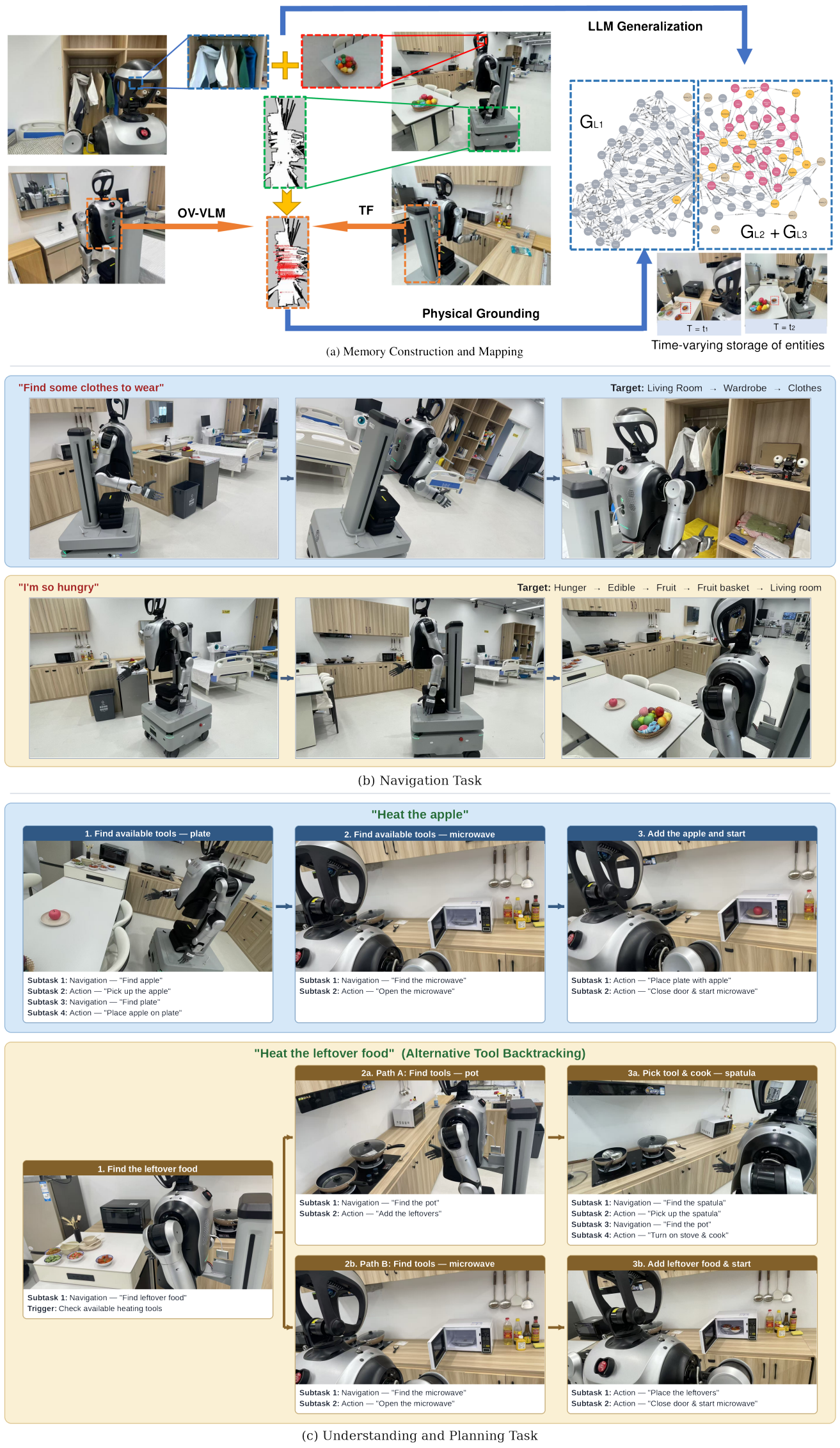

**Fig. 10. Complete Workflow in Real-Robot Environment of TRIAD.** a) Memory Construction and Mapping; b) Navigation Task; c) Closed-loop manipulation planning with human-assisted grasp abstraction and RGB/VLM state verification.

Across real-world navigation and multi-step manipulation trials (Fig. 10), TRIAD reliably executes affordance-constrained and alternative-tool backtracking tasks under real sensor noise, empirically validating the deployability of its tri-layer neuro-symbolic architecture.

## *D. Ablation Studies and Robustness Analysis*

**1) Unified Component Ablation on Identical 556-Episode Split.** To rigorously quantify the contribution of each architectural component within TRIAD without sample-split mismatch, we evaluate five unified variants on the exact 556-episode split (GPT-6.1-Sol): TRIAD (Full), w/o $G_{L1}$, w/o $G_{L2}$, w/o $G_{L3}$, and w/o EMU (Table VII, Fig. 11(a)):

**(i) Episodic Instance Layer (w/o $G_{L1}$):** Removing $G_{L1}$ triggers systemic collapse on T1-Nav (77.3% → 14.7% SR, -62.6%) and T2-LH (64.3% → 28.6% SR; GCR 89.2% → 55.1%). Short local T2-Implicit tasks decline modestly (99.0% → 94.0%) via $G_{L2}$/$G_{L3}$ and EMU retries, but cross-room disambiguation and 6–8-step state tracking fail without $G_{L1}$. (Its 1.33% T2-LH PVR is an early-abort artifact at 28.6% SR rather than genuine safety.)

**(ii) Affordance Ontology Layer (w/o $G_{L2}$):** Removing $G_{L2}$ primarily degrades T1-Nav (-7.3%, 77.3% → 70.0% SR; GCR 80.0% → 72.7%) as indirect functional queries lose category-level alias bridging, while manipulation shifts minimally (T2-Explicit 85.3%, T2-Implicit 98.5%, T2-LH 62.5%, PVR 1.59%) due to direct target naming and GL3 tool rules.

**(iii) Precondition–Effect Layer (w/o $G_{L3}$):** Disabling $G_{L3}$ alone does not reduce raw binary SR (edges slightly up to 87.3% Explicit, 100.0% Implicit, 67.9% T2-LH) because closed-loop EMU remains active: on GPT-6.1-Sol, greedy short sequences exploit reactive simulator error feedback to retry after failing, occasionally avoiding conservative symbolic detours in tight collision geometry. Crucially, this trial-and-error compensation incurs severe safety and efficiency costs: T2-LH PVR surges 5.5× (1.39% → 7.67%, missing-tool failures 1 → 13), T2-LH GCR drops (89.2% → 87.1%), and action efficiency degrades on T2-Explicit (SAS 0.840 → 0.769) and T2-Implicit (0.908 → 0.887). Because physical robots cannot learn constraints by violating them first, $G_{L3}$ is indispensable for proactive zero-violation planning.

**(iv) Closed-Loop EMU Controller (w/o EMU):** Disabling EMU barely affects one-shot T1-Nav (77.3% → 75.3%) but severely impairs multi-step manipulation under unmodeled occlusions or disturbances: T2-Implicit drops to 93.5% SR (PVR 3.17%), T2-Explicit to 82.7% (PVR 1.00%), and T2-LH PVR spikes 9× (1.39% → 12.56%). Thus, $G_{L3}$ ensures proactive pre-execution safety and efficiency, while EMU provides complementary runtime fault tolerance.

TABLE VII
UNIFIED COMPONENT ABLATION ON IDENTICAL 556-EPISODE SPLIT (BACKBONE: GPT-6.1-SOL)

| Variant | T1-Nav SR ↑ | T2-Expl. SR / SAS ↑ | T2-Impl. SR / PVR ↓ | T2-LH SR / GCR ↑/ PVR ↓ |
| --- | --- | --- | --- | --- |
| **TRIAD (Full)** | **77.3%** | 85.3% **/ 0.840** | 99.0% **/ 0.00%** | 64.3% **/ 89.2%/** 1.39% |
| w/o $G_{L1}$ | 14.7% | 76.7% / 0.759 | 94.0% / **0.00%** | 28.6% / 55.1%/ **1.33%** |
| w/o $G_{L2}$ | 70.0% | 85.3% / **0.840** | 98.5% / **0.00%** | 62.5% / 88.4%/ 1.59% |
| w/o $G_{L3}$ | **77.3%** | **87.3%** / 0.769 | **100.0%** / **0.00%** | **67.9%** / 87.1%/ 7.67% |
| w/o EMU | 75.3% | 82.7% / 0.827 | 93.5% / 3.17% | 62.5% / 87.8%/ 12.56% |

TABLE VIII
ROBUSTNESS UNDER RANDOM $G_{L3}$ PRECONDITION RULE DELETION ON LEVEL2 IMPLICIT (GPT-6.1-SOL, N = 200)

| $G_{L3}$ Rule Drop Rate | LLM+PDDL SR ↑ | LLM+PDDL PVR ↓ | TRIAD (+EMU) SR ↑ | TRIAD (+EMU) PVR ↓ | SR Gain |
| --- | --- | --- | --- | --- | --- |
| 0% (Nominal) | **93.5%** | 3.17% | **99.0%** | **0.00%** | +5.5% |
| 10% Deleted | 77.5% | 1.83% | 97.5% | **0.00%** | +20.0% |
| 20% Deleted | 61.0% | **1.17%** | 98.0% | **0.00%** | +37.0% |
| 30% Deleted | 50.5% | **1.17%** | 98.0% | **0.00%** | **+47.5%** |

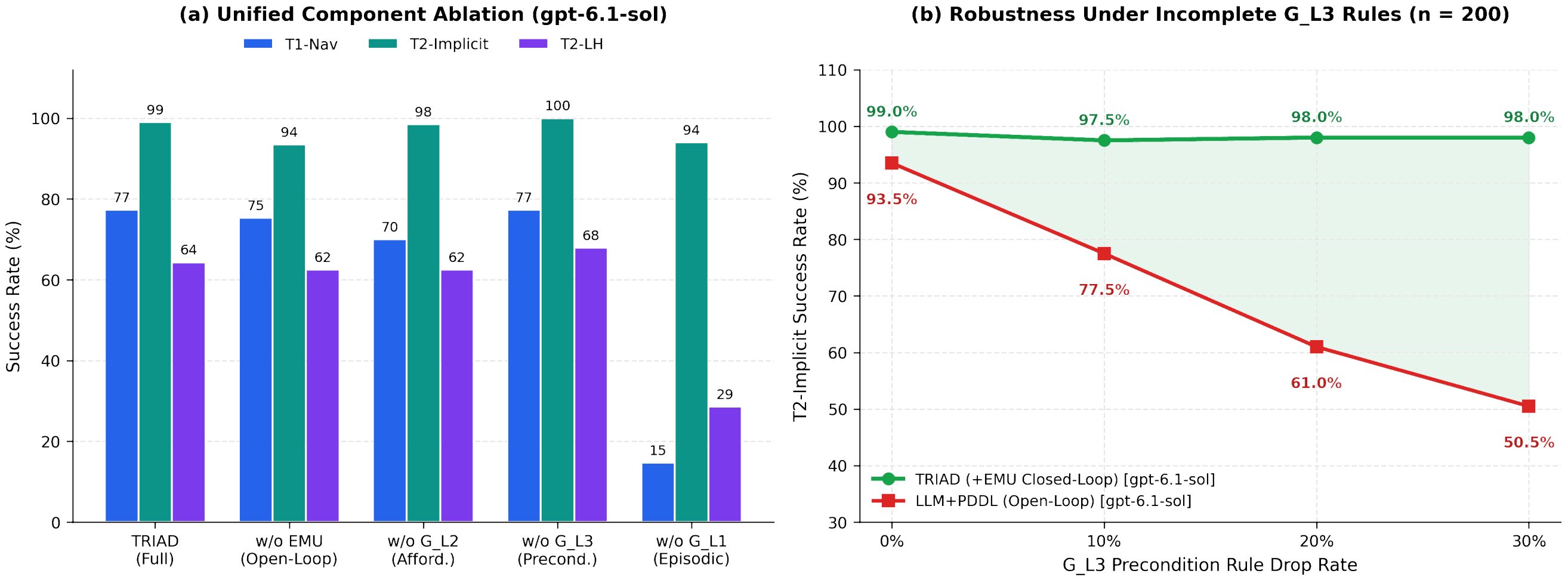

**Fig. 11. Unified component ablation and GL3 rule-deletion robustness (GPT-6.1-Sol).** (a) Ablation across the identical 556-episode split isolating $G_{L1}$, $G_{L2}$, $G_{L3}$, and EMU; (b) stress test under 0%–30% random deletion of $G_{L3}$ schemas, showing closed-loop TRIAD (+EMU) sustaining 97.5%–98.0% SR with 0.00% PVR while open-loop LLM+PDDL collapses to 50.5%.

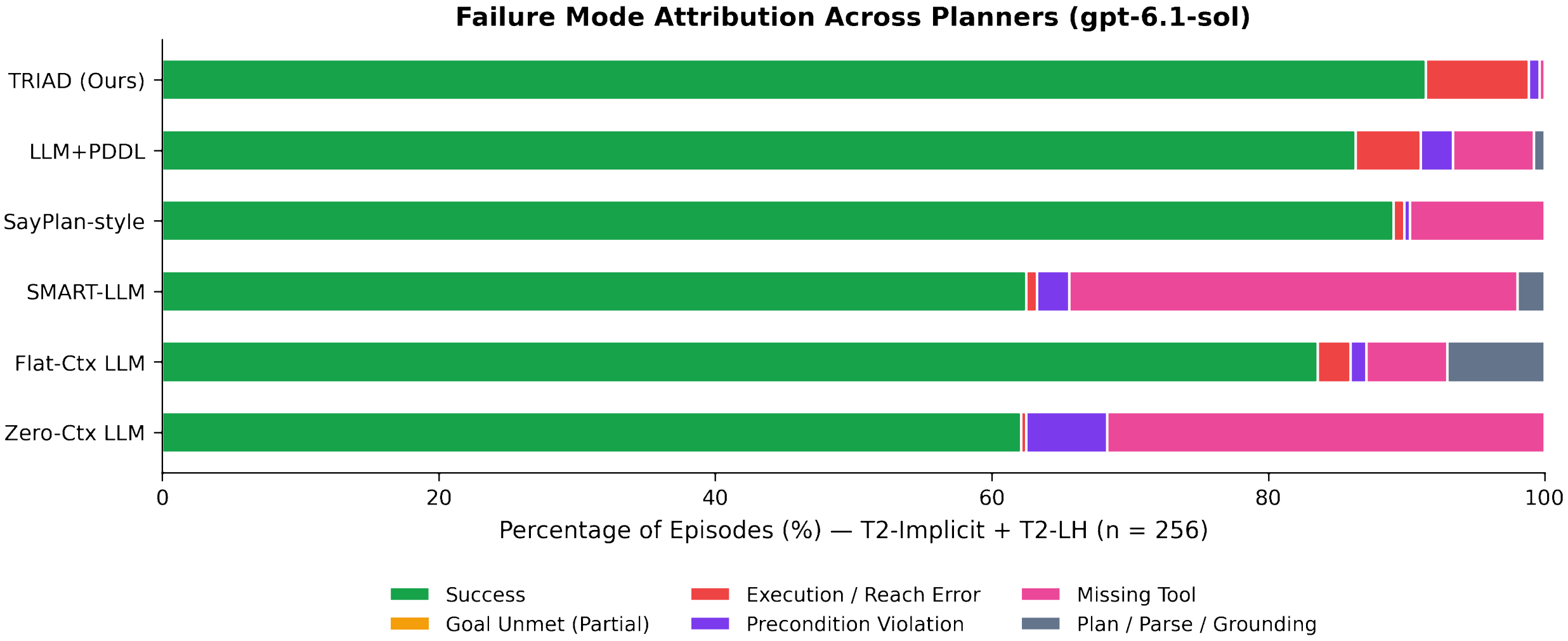

**Fig. 12. Root failure mode attribution across six planners on Level 2 Implicit + Level 3 Long-Horizon.** TRIAD recorded one missing-tool failure and two precondition violations, together accounting for 3 of 256 episodes (1.17%).

**2) Robustness Under Incomplete $G_{L3}$ Rules.** Randomly deleting 10%–30% of $G_{L3}$ schemas on Level 2 Implicit (Table VIII, Fig. 11(b)) causes open-loop LLM+PDDL to drop monotonically from 93.5% to 50.5% SR (-43.0%) due to solver deadlocks. In contrast, closed-loop TRIAD (+EMU) synthesizes local repair patches, sustaining 97.5%–98.0% SR at 0.00% PVR under 30% deletion (+47.5% over LLM+PDDL).

**3) Zero-Shot Layout Generalization and Root Failure Mode Attribution.** Across Seen (n = 542) vs. Unseen (n = 14) FloorPlans, TRIAD remains nearly invariant (86.0% vs. 85.7% SR, 1.69% PVR on GPT-6.1-Sol; 85.4% vs. 85.7% on Claude-Sonnet-5.5), whereas Flat-Context LLM drops -16.3% (80.6% → 64.3% SR, 9.21% PVR). Across all 256 Level 2 + Level 3 episodes (Fig. 12), TRIAD cuts Missing-Tool and Precondition-Violation failures from >34% (Zero-Context/SMART-LLM) and 7%–12% (other baselines) to 1.17% combined, leaving mainly low-level reachability errors.

## VII. Limitations And Future Work

We transparently highlight two current limitations: (1) Human-in-the-Loop Physical Manipulation: while TRIAD demonstrates autonomous semantic navigation and closed-loop high-level planning on physical hardware, fine-grained manipulation currently relies on a human-in-the-loop abstraction; integrating whole-body grasping primitives via $\beta$ and conducting large-scale quantitative real-robot trials are immediate next steps. (2) Deterministic Symbolic Schemas vs. Probabilistic Dynamics: $G_{L3}$ models deterministic precondition–effect constraints rather than probabilistic causal interventions [39]; extending $G_{L3}$ with uncertainty-aware transition models will better capture stochastic manipulation outcomes.

## VIII. Conclusion

In this paper, we presented TRIAD, a neuro-symbolic planning framework anchored on a persistent Tri-Layer Embodied Knowledge Graph ($G_{L1}$ instance topology, $G_{L2}$ affordances, $G_{L3}$ precondition–effect schemas). Across 556 TLS-Bench episodes in AI2-THOR under strict information parity, three findings emerge: (1) Dual-Pathway Topological Search over $G_{L1}$/$G_{L2}$ resolves topological aliasing and functional queries (77.3% Oracle and 60.0% discrete navigation SR, 0.595 SPL; 80.0% vs. 13.3% for ReMEmbR on affordance queries); (2) Recursive Precondition Backtracking over $G_{L3}$ with closed-loop EMU repair achieves 99.0% implicit manipulation SR (0.00% PVR), cuts long-horizon PVR by 16×–17× (1.39% PVR, 89.2% GCR), enables Claude-Haiku-5.5 (89.8%) to surpass bare flagships (62.1%) by +27.7%, and sustains 98.0% SR under 30% rule deletion; and (3) semantic decoupling validates zero-shot transfer to a wheeled-arm robot. Future work will integrate autonomous whole-body grasping and uncertainty-aware $G_{L3}$ transition models for stochastic, multi-agent outdoor environments.